\documentclass[11pt,letterpaper]{article}
\usepackage[margin=1in]{geometry}
\usepackage{times}
\usepackage[T1]{fontenc}
\usepackage{amsmath}
\usepackage{graphicx}
\usepackage{booktabs}
\usepackage{multirow}
\usepackage[round]{natbib}
\usepackage[hyphens]{url}
\usepackage[colorlinks=true,linkcolor=black,citecolor=blue,urlcolor=blue]{hyperref}
\usepackage{caption}
\usepackage{algorithm}
\usepackage{algpseudocode}
\usepackage{fancyvrb}
\title{Hierarchical LLM-as-a-Judge for Enterprise Model Governance:\\ Risk-Aware ML Release Decisions through Context Engineering}
\author{Sumit Wadhwa, Victor Caetano, Ehsan Davani, Hemant Deshpande\\[6pt] \normalsize Dell Technologies}
\date{}

\begin{document}
\maketitle

\begin{abstract}
Enterprise machine learning (ML) governance requires interpreting thousands of monitoring signals to assess release readiness. Although metric generation is increasingly automated, evidence interpretation, diagnosis, and release decisions remain largely dependent on human expertise. We present a hierarchical LLM-as-a-Judge framework for risk-aware ML release governance, representing, to our knowledge, one of the first reported industrial deployments of this approach across a portfolio of predictive ML models. A deterministic context-engineering layer calibrates approximately 1,000 signals per model against historical behavior and prioritizes them into structured scorecards. Three LLM stages perform model-level evidence synthesis, cross-model portfolio reasoning, and diagnostic assessment, incorporating portfolio-level findings into individual Go, Conditional-Go, or No-Go recommendations. Human reviewers retain final release authority. Across the same approximately 200 release decisions evaluated under three configurations, the full framework improves Go precision from 57\% to 96\% and Go recall from 17\% to 80\%, while reducing deferrals from 65\% to 11\% relative to naive prompting, with only one incorrect Go recommendation where the relevant evidence was available to the agent. In an enterprise deployment spanning approximately 40 models, committed portfolio review turnaround decreased from weeks to days with the same review team. We provide a statistical formulation, a hierarchical governance algorithm, an evaluation protocol, and safeguards designed to mitigate automation bias and preserve localized exceptions. The framework extends LLM-as-a-Judge to quantitative ML lifecycle management and demonstrates the potential of context engineering for scalable, human-supervised model governance.
\end{abstract}

\section{Introduction}

As ML training and deployment pipelines have become increasingly automated, model release governance has emerged as a significant bottleneck, often gating the ability to scale enterprise ML operations \citep{sculley2015hidden,amershi2019se4ml,paleyes2022challenges,shankar2022operationalizing}. Modern pipelines can retrain dozens of models in hours, yet a human reviewer must still determine whether each model is safe to promote to production. Unlike traditional software release checks, model-release decisions depend on statistical evidence, business context, and evolving governance policies. As model portfolios grow, the effort required to review and diagnose model health often grows faster than the effort required to train the models themselves.

\paragraph{Where the signals come from.} Our setting is a portfolio of about 40 tabular models, ensemble models (decision-tree ensembles such as XGBoost and LightGBM) and additive models (generalized additive models, explainable boosting machines, and linear regression), that support recommendation and forecasting decisions across regions, product lines, and order sizes. A ``model'' here is not a single classifier with one output; each release is evaluated separately for every business segment it serves. For each model, a reviewer examines predictive performance (for example, $R^2$, error, and ranking metrics), business impact (KPIs tied to the decisions the model drives), service levels (latency, coverage, and failure rates), drift (distribution shift in inputs and outputs), and output diversity, each computed overall and per segment. Drift is monitored not only at the feature level but also within feature segments such as decision-tree split ranges and regional cohorts. Multiplying metric families by segments and features is what produces roughly a thousand signals per model: ten core metrics evaluated over fifty segment combinations already yield 500 signals before any drift statistic is added.

None of these signals depends on the model family. Performance, business impact, service levels, drift, and output diversity can be computed for any trained model, whether a gradient-boosted tree, a generalized additive model, or a deep neural network, and feature-contribution signals can be added for any of them through model-agnostic attribution methods such as SHAP \citep{lundberg2017shap}. The architecture is therefore model-family-agnostic by design, with empirical validation limited to the evaluated ensemble and additive models.

Three properties make this process difficult to scale:
\begin{itemize}
\item \textbf{Volume.} Around a thousand signals per model and tens of thousands per release across the portfolio.
\item \textbf{Tacit thresholds.} Acceptance criteria are often based on reviewer experience rather than explicit policy, creating variability across reviewers and releases.
\item \textbf{Diagnosis cost.} Understanding performance degradation requires manually connecting performance changes, drift patterns, service levels, and business context.
\end{itemize}

Simply handing these signals to an LLM is not sufficient. Without context, the model has no understanding of what is normal for a particular system and can over-approve, over-defer, or misinterpret numerical evidence; long, unfiltered inputs also degrade how reliably LLMs use the information they contain \citep{liu2024lost}. Effective governance requires both calibrated evidence and consistent reasoning over that evidence.

To our knowledge, this work is among the first reported industrial deployments of a hierarchical LLM-as-a-Judge framework that integrates historically calibrated quantitative model-health evidence, cross-model portfolio reasoning, and human-in-the-loop release recommendations for predictive ML models. We demonstrate the framework in an enterprise production environment and describe its statistical formulation, algorithm (Algorithm~\ref{alg:framework}), evaluation protocol, and a synthetic end-to-end example (Appendix~\ref{app:example}). The framework contributes to both LLM-based evaluation, by extending judging from generated content to quantitative evidence about trained models, and production ML governance, by adding a decision layer on top of existing monitoring and validation infrastructure.

\paragraph{Contributions.}
\begin{itemize}
\item A hierarchical LLM-as-a-Judge framework that transforms thousands of quantitative model-health signals into model-level findings, a portfolio-level risk assessment, and a three-way release recommendation, with deterministic code establishing every number the LLM reasons over.
\item A return path from portfolio review to individual release decisions: findings shared across models, such as a common upstream feature shift, inform each affected model's recommendation, while the model-level evidence is preserved for human review.
\item A context-engineering layer that filters and prioritizes roughly a thousand raw signals per model into a calibrated scorecard, using model-specific historical acceptance ranges and an aggregate release risk score.
\item An evaluation protocol for governance agents that separates decision-level agreement from No-Go recommendation validity, distinguishes reasoning errors from out-of-context errors, and treats deferral and human override as first-class outcomes.
\item A production case study across approximately 40 models with per-stage confusion matrices, confidence intervals, and productivity impact, together with a reusable algorithm and a synthetic worked example.
\end{itemize}

\section{Related Work}

\paragraph{Production ML governance.} Production ML platforms such as TFX \citep{baylor2017tfx} introduced systematic approaches for deploying and validating ML systems at scale, and the ML Test Score \citep{breck2017mltest} proposed a rubric for production readiness. Data validation systems check inputs before training and serving \citep{breck2019datavalidation,schelter2018dataquality}, and MLOps surveys and interview studies document that monitoring and release decisions remain largely manual \citep{kreuzberger2023mlops,shankar2022operationalizing,paleyes2022challenges}. On the governance side, model cards standardize model reporting \citep{mitchell2019modelcards}, internal algorithmic auditing frameworks define accountability checkpoints \citep{raji2020closing}, and the NIST AI Risk Management Framework calls for ongoing measurement and human oversight \citep{nist2023airmf}. Production tooling also automates parts of release validation: the TFX Evaluator compares candidate models against thresholds and baselines before deployment \citep{tfxevaluator}, and the SageMaker Model Dashboard surfaces threshold breaches across monitored models \citep{sagemakerdashboard}. These works define \emph{what} to measure and document; our system addresses \emph{interpreting} those measurements at portfolio scale.

\paragraph{Monitoring and drift.} Drift and dataset-shift detection is well studied \citep{gama2014survey,lu2019conceptdrift,rabanser2019failing}, and production monitoring tools combine performance, data, and drift monitoring \citep{klaise2020monitoring}. Classical statistics such as the population stability index \citep{siddiqi2006credit} and the Kolmogorov--Smirnov test \citep{massey1951ks} remain standard in practice. Model assertions flag problematic model behavior for inspection \citep{kang2020assertions}, Slice Finder identifies data slices where a model underperforms \citep{chung2019slicefinder}, and the Machine Learning Monitoring Agent of \citet{hu2025mlops} triggers retraining of forecasting models through statistical tests on streaming losses while keeping an engineer in the loop. With hundreds of such tests per model, the practical challenge shifts from detecting deviations to prioritizing them; our Tier~0 layer addresses this alert-prioritization problem.

\paragraph{LLM-as-a-judge.} MT-Bench and Chatbot Arena \citep{zheng2023judging}, G-Eval \citep{liu2023geval}, and Prometheus \citep{kim2024prometheus} established LLMs as evaluators, primarily of generated text; \citet{gu2024survey} survey reliability and bias in this paradigm, and quantitative LLM judges calibrate judge scores against human scores through post-hoc regression \citep{sahoo2025quantitative}; our calibration instead targets the input evidence, against each model's prior runs. Closer to release governance, GoNoGo \citep{khoee2024gonogo} uses LLM agents to help release managers analyze software test results for go/no-go decisions, and case-aware LLM-as-a-judge evaluation \citep{chhabra2026caseaware} scores enterprise RAG assistants with severity-banded metrics to support release gating. In current practice, LLM judges serve as release gates for LLM applications: they score prompts, responses, retrieval quality, or agent traces before a change ships. Our setting differs in two ways. The object being governed is a trained ML model of any family, and the evidence is quantitative governance signals rather than generated text; and the objective is not to score one artifact but to diagnose degradation and synthesize findings across a portfolio.

\paragraph{Context and memory for LLM agents.} Retrieval augmentation grounds generation in external evidence \citep{lewis2020rag}, multi-stage summarization condenses long inputs in successive passes \citep{zhang2022summn}, structured reasoning and tool use improve multi-step decisions \citep{wei2022cot,yao2023react}, and agent memory architectures store past experiences for later use \citep{park2023generative,shinn2023reflexion}. Our agent applies these ideas to numerical governance evidence: the context is computed and calibrated deterministically, and the episodic memory stores past runs and reviewer decisions that define what ``normal'' means for each model.

\paragraph{Deferral and human--AI decision-making.} Selective classification and learning to defer let a model abstain when uncertain \citep{chow1970reject,geifman2017selective,madras2018predict,mozannar2020consistent}; our Conditional-Go recommendation is a deferral option of this kind. Human--AI teams do not automatically outperform either member \citep{bansal2021whole}, and automation bias, over-reliance on automated recommendations, is a long-documented risk \citep{parasuraman1997humans,parasuraman2010complacency,goddard2012automation}; interventions that force independent deliberation can reduce it \citep{bucinca2021trust}. Aggregation bias is a recognized source of harm in ML systems \citep{suresh2021framework}; in summarization pipelines a related risk is the masking of local exceptions, where a summary hides a severe deviation in one model or segment. Section~\ref{sec:safeguards} describes how the design addresses both.

\paragraph{What is new.} Existing systems compare candidate models against baselines, monitor many models for threshold violations, adapt retraining to historical performance, and apply LLM judges to software test evidence or generated content. These motivate a different question: how can evidence shared across a portfolio inform the release decision for an individual predictive model? The individual techniques we use (statistical thresholds, historical baselines, hierarchical summarization, and LLM judges) are established. Our contribution is how they are combined and evaluated for quantitative release governance: (i) acceptance ranges that are model-specific and calibrated against past reviewer decisions with strict temporal separation, so the LLM judges each model against its own normal; (ii) a hierarchy in which the LLM reasons only over deterministic, traceable evidence, with portfolio-level findings feeding back into each model's three-way recommendation; and (iii) an evaluation protocol that separates reasoning errors from out-of-context errors, and decision-level agreement from No-Go recommendation validity, distinctions that plain agreement metrics hide. Table~\ref{tab:related} positions the work against its closest precedents; an unreported capability in a cited work is not evidence that the work lacks it.

\begin{table}[t]
\centering
\small
\begin{tabular}{p{3.3cm}p{5.4cm}p{5.6cm}}
\toprule
\textbf{Work and unit} & \textbf{Evidence and action} & \textbf{Distinction in this work} \\
\midrule
GoNoGo \citep{khoee2024gonogo}; automotive software tests & LLM agents interpret tabular test results for release managers & Unit of analysis is a predictive model within a portfolio \\
\citet{chhabra2026caseaware}; enterprise RAG cases & Severity-aware LLM scoring supports regression checks and release gating & Judges model health across segments and time rather than dialogue quality \\
\citet{hu2025mlops}; forecasting streams & Statistical tests on streaming losses trigger retraining with engineer oversight & Uses model history to support a human release decision across a portfolio \\
TFX Evaluator \citep{tfxevaluator}; candidate models & Compares candidate metrics with thresholds and baselines before deployment & Explains exceptions and gives reviewers an explicit deferral option \\
SageMaker Model Dashboard \citep{sagemakerdashboard}; monitored models & Surfaces threshold breaches across models & Synthesizes recurring issues across models and feeds them into each recommendation \\
Quantitative LLM judges \citep{sahoo2025quantitative}; LLM output scores & Regression aligns judge scores with human feedback & Calibrates the input evidence against prior model runs; a different calibration target \\
Model assertions \citep{kang2020assertions}; model predictions & Domain assertions flag problematic behavior for inspection & Combines signals into a release scorecard and portfolio assessment \\
Slice Finder \citep{chung2019slicefinder}; data slices & Finds slices with problematic performance & Keeps affected segments visible through portfolio summarization \\
\bottomrule
\end{tabular}
\caption{Closest precedents. Each row describes the cited work's evidence and action, and how the proposed workflow differs in unit of analysis or decision supported.}
\label{tab:related}
\end{table}

\section{System Architecture}

\begin{figure}[t]
\centering
\includegraphics[width=0.78\textwidth]{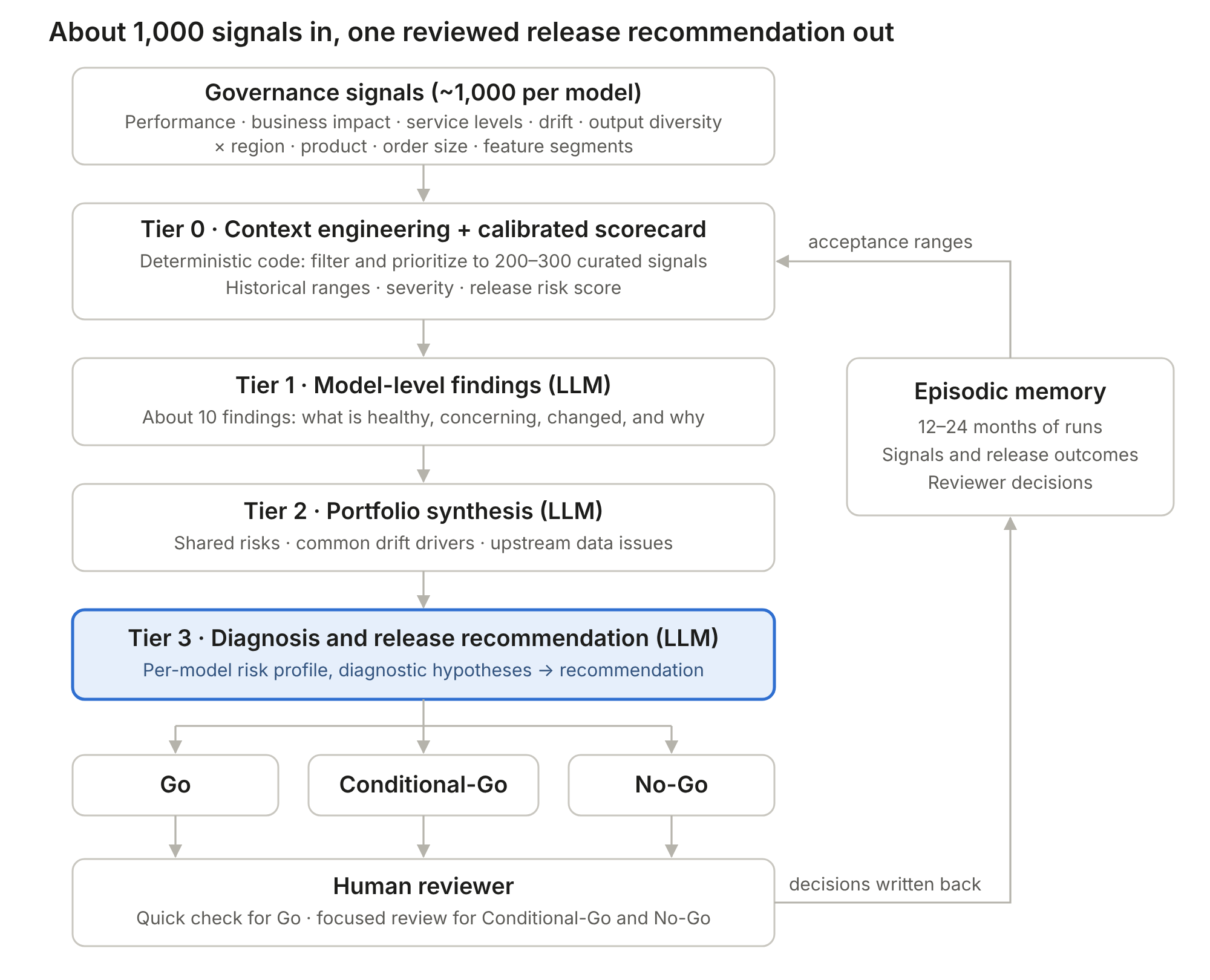}
\caption{Hierarchical judge architecture with episodic-memory feedback. Tier~0 is deterministic; Tiers~1--3 are LLM stages. Reviewer decisions are written back to memory and used to calibrate acceptance ranges for later releases.}
\label{fig:architecture}
\end{figure}

The architecture follows a simple principle: deterministic code establishes the facts; the LLM interprets those facts, identifies patterns, and communicates them to reviewers. Figure~\ref{fig:architecture} shows the four tiers and the episodic memory that feeds them.

\subsection{Tier 0: Context Engineering and Calibrated Scorecard}

Not all signals are equally informative. With roughly a thousand signals, some will fall outside their normal range by chance in every release, so counting flags alone would overwhelm reviewers with false alarms. Tier~0 applies statistical filtering, prioritization, and historical calibration to reduce the review surface from roughly one thousand raw signals to approximately 200 to 300 curated signals per model.

\paragraph{Acceptance ranges.} For signal $s$ of model $m$, let $H_s$ be its values over the model's own runs in the previous 12 to 24 months, using only releases that precede the one being evaluated. The acceptance range is $[\ell_s, u_s]$, where $\ell_s$ and $u_s$ are the 5th and 95th percentiles of $H_s$. Each signal also carries an absolute floor $f_s$ that applies regardless of history. When a model has too few historical runs for stable percentiles, as with a newly deployed model, the scorecard falls back to the floors and policy rules.

\paragraph{Deviation.} With range width $w_s = \max(u_s - \ell_s,\ \epsilon_s)$, where $\epsilon_s$ is a minimum width set per signal family so that a signal with near-constant history does not produce unbounded deviations, the normalized deviation of the current value $x_s$ is
\begin{equation}\label{eq:deviation}
d_s =
\begin{cases}
\max\!\left(0,\ \dfrac{\ell_s - x_s}{w_s}\right) & \text{if higher is better,}\\[8pt]
\max\!\left(0,\ \dfrac{x_s - u_s}{w_s}\right) & \text{if lower is better (e.g., error, drift).}
\end{cases}
\end{equation}
A signal inside its historical range has $d_s = 0$, however different it is from the previous run.

\paragraph{Drift.} For each feature and feature segment, drift is measured with standard statistics such as the population stability index, $\mathrm{PSI} = \sum_i (a_i - e_i)\ln(a_i/e_i)$ over binned actual and expected proportions \citep{siddiqi2006credit}, or the two-sample Kolmogorov--Smirnov statistic comparing the current window with a reference window \citep{massey1951ks}. Drift is treated as meaningful only when it exceeds a defined threshold, and then enters the scorecard as a lower-is-better signal.

\paragraph{Prioritization.} Each signal has a severity weight $\sigma_s$ (by signal family, e.g., a top KPI outweighs a secondary diagnostic) and a business-importance weight $\beta_s$ (by the criticality of the model and segment). Signals are ranked by priority $\pi_s = d_s\,\sigma_s\,\beta_s$. Mandatory signals are always retained: every floor violation and a fixed set of core signals (each model's top KPIs), shown even when healthy so that the LLM sees both problems and the context around them. The remaining capacity, up to 200 to 300 signals in total, is filled with out-of-range signals in priority order.

\paragraph{Release risk score.} The risk score aggregates how many signals fall outside their ranges, by how much, and how critical they are:
\begin{equation}\label{eq:risk}
R_m = \frac{\sum_s \sigma_s \beta_s \min(d_s, c)}{\sum_s \sigma_s \beta_s},
\end{equation}
where the cap $c$ prevents one extreme signal from dominating. Floor violations are flagged independently of $R_m$ and are passed to every LLM tier as separate evidence, so a low aggregate score cannot offset them.

\paragraph{Calibration against reviewer decisions.} The percentile levels and absolute floors are adjusted per signal family so that thresholding reproduces past reviewer decisions on earlier releases. Calibration uses only releases that precede the evaluated release.

\paragraph{What is filtered and what is kept.} A secondary error metric in a low-volume segment that moved from one run to the next but stayed inside its historical range is filtered out. A top KPI of a business-critical segment that falls below its 5th percentile, a drift statistic above threshold on a high-importance feature, or any floor violation is kept and ranked near the top. Table~\ref{tab:scorecard} shows the structure of the resulting scorecard.

\begin{table}[t]
\centering
\small
\begin{tabular}{llcccl}
\toprule
\textbf{Signal} & \textbf{Segment} & \textbf{Current} & \textbf{Range (P5--P95)} & \textbf{$d_s$} & \textbf{Priority / status} \\
\midrule
Top KPI & Region A, critical & 0.71 & 0.78--0.86 & 0.88 & High; out of range \\
$R^2$ & Product line B & 0.64 & 0.60--0.82 & 0 & Core; in range \\
PSI, top feature & Region C & 0.31 & 0.02--0.12 & 1.90 & High; drift above threshold \\
Latency p95 & All & 180 ms & 140--210 ms & 0 & Core; in range \\
Secondary error & Small segment D & 0.12 & 0.08--0.15 & 0 & Filtered out \\
\bottomrule
\end{tabular}
\caption{Structure of the calibrated scorecard (illustrative values). Each row also carries severity and business-importance weights, the floor, and the signal's recent history; the model-level release risk score $R_m$ is attached to the scorecard.}
\label{tab:scorecard}
\end{table}

\subsection{Episodic Memory}

Every run writes its governance signals, scorecard, recommendation, and the reviewer's final decision, including any override and its stated reason, to an episodic memory. The memory serves two purposes. First, it supplies the 12- to 24-month history from which acceptance ranges are computed, so that each model is judged against its own behavior. Second, reviewer decisions written back to memory are what Tier~0 is calibrated against, so the system's notion of ``acceptable'' tracks how the review team actually decides. Because memory is append-only and ranges are recomputed per release, calibration never uses decisions from the release being evaluated.

Memory reaches the LLM in two forms. The main one is indirect: the acceptance ranges, floors, and deviations in the scorecard are all derived from memory, so every Tier~1 judgment is already made relative to the model's history. The second is direct: Tier~1 also receives a compact record of the model's recent releases from memory, namely what was found, what was recommended, and what the reviewer decided. In our experience, the history-derived ranges contribute most of the value; the direct record mainly helps the LLM recognize recurring issues and explain whether a deviation was seen and accepted before.

\subsection{Tier 1: Model-Level Findings}

The first LLM stage receives the curated scorecard for one model and surfaces the findings most relevant to model health, release readiness, and reviewer attention. Rather than summarizing metrics, the objective is to identify what is healthy, what is concerning, what has changed, and why it matters. Output typically consists of about 10 key findings, each citing the signals that support it. Diagnosis of causes is deferred to Tier~3, where the portfolio view is available.

\subsection{Tier 2: Portfolio Synthesis}

A second LLM stage consumes findings across all models in the release portfolio and produces a portfolio-level assessment. It identifies shared risk patterns, common drift drivers, upstream data issues, and portfolio-wide performance trends, and reports how many models each pattern affects. By reasoning over findings rather than tens of thousands of raw metrics, the system produces a concise view of release readiness across the portfolio.

\subsection{Tier 3: Diagnosis and Release Recommendation}

The final stage runs once per model. It combines the model's findings, the portfolio-level synthesis, and the model's risk score, and applies the model's own risk profile: policy conditions that are specific to the model and to particular regions or segments, such as a tighter KPI tolerance for a business-critical region. It then forms diagnostic hypotheses for that model and produces a recommendation: Go, Conditional-Go, or No-Go.

\paragraph{Diagnosis.} Diagnosis takes place after portfolio synthesis. When performance declines, Tier~3 examines KPIs at multiple levels (overall, product, region, and their combinations) to locate where the decline occurs and whether it is local or global. The framework generates evidence-grounded diagnostic hypotheses by relating localized performance degradation to distribution shifts and cross-model patterns, such as data drift in the affected segments or a possible change in feature--target relationships. These hypotheses support targeted human investigation and require independent confirmation; they do not establish a root cause.

\paragraph{Portfolio-to-model feedback.} Tier~3 is where the portfolio view returns to individual decisions. A cause that Tier~2 identifies across several models, such as a shared upstream feature shift, is attached to the recommendation of every affected model, so a deviation that looks minor in one model is judged in light of the same pattern elsewhere. Conversely, a severe exception confined to one model stays in that model's recommendation and is not diluted by an otherwise healthy portfolio. Appendix~\ref{app:example} traces both cases through a synthetic portfolio.

\paragraph{Asymmetric cost.} The cost of a false Go is substantially higher than the cost of a false No-Go: a false approval can deploy a degraded model, while a false rejection typically incurs only additional review effort. The system is therefore intentionally conservative. Go requires both low measured risk and consistent supporting evidence; when evidence is mixed, the system returns Conditional-Go and escalates to review rather than approving.

\subsection{Implementation}

All LLM stages run on gpt-oss-20b \citep{openai2025gptoss}, an open-weight model, through controlled workflows. Using a smaller open-weight model is consistent with prior enterprise work showing that domain-adapted small language models can handle structured prediction tasks without massively scaled models \citep{nath2025slm}. Each tier receives a structured JSON input (the curated scorecard for Tier~1, the set of model findings for Tier~2) together with the governance policy and output schema, and returns structured output. The LLM cannot alter underlying metrics or calculated scores; every number in a finding is traceable to a scorecard entry. Algorithm~\ref{alg:framework} summarizes the full workflow.

\begin{algorithm}[t]
\caption{Hierarchical LLM-as-a-Judge release governance for one release cycle}
\label{alg:framework}
\small
\begin{algorithmic}[1]
\Require Portfolio $\mathcal{M}$; current signals $x_{m,s}$; episodic memory $E$ restricted to releases before the current one; governance policy $P$ and per-model risk profiles $P_m$ (model-, region-, and segment-specific conditions); floors $f_s$, weights $\sigma_s, \beta_s$, minimum widths $\epsilon_s$; capacity $K$
\Ensure For each $m \in \mathcal{M}$: recommendation, rationale, diagnostic hypotheses, and cited evidence
\For{each model $m \in \mathcal{M}$} \Comment{Tier 0: deterministic}
  \State $V_m \gets \emptyset$
  \For{each signal $s$ of $m$}
    \If{$x_{m,s}$ breaches floor $f_s$} \State $V_m \gets V_m \cup \{s\}$ \EndIf
    \State $H_s \gets$ values of $s$ in $E$ over the last 12--24 months
    \If{$H_s$ too short for stable percentiles} \State use floors and policy rules only for $s$ \Comment{cold start}
    \Else
      \State $\ell_s, u_s \gets$ calibrated lower and upper percentiles of $H_s$ \Comment{default P5, P95}
      \State $w_s \gets \max(u_s - \ell_s, \epsilon_s)$; compute $d_s$ by Eq.~\eqref{eq:deviation}; $\pi_s \gets d_s \, \sigma_s \, \beta_s$
    \EndIf
  \EndFor
  \State $C_m \gets V_m \cup$ core signals $\cup$ top-ranked out-of-range signals by $\pi_s$, up to $K$
  \State $R_m \gets$ risk score by Eq.~\eqref{eq:risk}
  \State $\mathit{hist}_m \gets$ recent findings, recommendations, and reviewer decisions for $m$ from $E$
\EndFor
\For{each model $m \in \mathcal{M}$} \Comment{Tier 1: model-level findings (LLM)}
  \State $F_m \gets \textsc{LLM}(P, C_m, V_m, R_m, \mathit{hist}_m)$ \Comment{about 10 findings, each citing signals}
\EndFor
\State $G \gets \textsc{LLM}(P, \{F_m, V_m, R_m\}_{m \in \mathcal{M}})$ \Comment{Tier 2: shared patterns, affected-model counts}
\For{each model $m \in \mathcal{M}$} \Comment{Tier 3: diagnosis and recommendation (LLM)}
  \State $(D_m, y_m, \mathit{rationale}_m) \gets \textsc{LLM}(P_m, F_m, C_m, V_m, G, R_m)$
  \Statex \hspace{\algorithmicindent}\Comment{$D_m$: diagnostic hypotheses; $y_m \in \{\text{Go}, \text{Conditional-Go}, \text{No-Go}\}$;}
  \Statex \hspace{\algorithmicindent}\Comment{$P_m$ includes the asymmetric-cost rule: mixed evidence $\rightarrow$ Conditional-Go}
\EndFor
\State Reviewers decide each release; write signals, $y_m$, decision, and override reason to $E$
\end{algorithmic}
\end{algorithm}

\section{From Rules to Calibrated Context}

The system reached its current form in three stages, which we also use as evaluation conditions.

\begin{enumerate}
\item \textbf{Naive prompting.} The LLM received model metrics with a general instruction to assess release readiness.
\item \textbf{Structured prompts with policy rules.} Expert-defined governance rules were added. A typical rule flagged a No-Go when a top KPI of a business-critical model dropped by more than 10\%. Rules worked for a small number of metrics but became hard to maintain as signals grew, and rules based only on a model's baseline and most recent run often could not distinguish normal variation from real degradation.
\item \textbf{Policy rules + calibrated scorecard + historical context.} The full Tier~0 layer and episodic memory described above, so that judgments are made relative to how each model has actually behaved over time.
\end{enumerate}

\noindent For example, a drop in a key metric from 0.80 to 0.60 can be normal for a model whose history regularly spans that range. Under a fixed rule, that drop triggers a No-Go; with historical context, the judge can recommend Go and cite the range as its reason.

\section{Evaluation Protocol}

\paragraph{Decisions and ground truth.} All three stages are evaluated on the same set of approximately 200 model-release decisions, so differences between stages are paired comparisons on identical cases rather than the result of different release mixes. The reference label is the reviewer's final decision, Go or No-Go. A release that receives No-Go, is fixed, and is re-reviewed produces a new decision. Across stages, about 82\% of reviewer decisions are Go.

\paragraph{Temporal separation.} Acceptance ranges and floors are computed only from releases preceding each evaluated release, so no evaluated decision contributes to the calibration used to judge it.

\paragraph{Deferral.} Conditional-Go routes a release to focused human review. It is reported as a deferral rate and is not counted as a Go when computing Go precision and recall.

\paragraph{Two kinds of error.} An incorrect Go is classified as a \emph{reasoning error} when the evidence needed to reject the release was present in the agent's input, and as an \emph{out-of-context error} when the deciding information was not yet observable in the data, for example a planned change in feature definitions or a market shift. Out-of-context errors are reported, not excluded.

\paragraph{Decision-level precision versus recommendation validity.} A reviewer can override a correct recommendation. When the agent issues No-Go and the release still ships, the reviewer either accepted a real, documented risk or judged that the flagged issue was not material. We report decision-level No-Go precision, where every such override counts as an error, and No-Go recommendation validity, where a No-Go counts as valid if the reviewer confirmed that the issue it flagged was real, whether the issue was then remediated or the risk accepted. The unit is the recommendation, not each finding within it, and validity does not establish that the suggested causes were correct.

\paragraph{Statistics.} Proportions are reported with 95\% Wilson score intervals \citep{wilson1927probable}. These intervals treat decisions as independent. In practice, decisions are clustered within roughly 40 models that are reviewed repeatedly, so the intervals may underestimate uncertainty; a bootstrap that resamples models rather than decisions would account for this dependence.

\section{Results}

The system is deployed in production across approximately 40 models. Table~\ref{tab:metrics} reports decision quality for each stage; the full decision counts and additional metrics are in Appendix~\ref{app:counts}.

\begin{table}[t]
\centering
\small
\begin{tabular}{lccc}
\toprule
\textbf{Metric} & \textbf{Naive} & \textbf{Policy rules} & \textbf{Full framework} \\
\midrule
Go precision & 57\% & 80\% & 96\% \ (91--98) \\
Go recall & 17\% & 44\% & 80\% \ (73--85) \\
Go F1 & 0.26 & 0.57 & 0.87 \\
No-Go precision, decision level & 18\% & 47\% & 62\% \ (47--75) \\
No-Go recommendation validity & 50\% & 84\% & 95\% \ (84--99) \\
No-Go recall & 11\% & 25\% & 72\% \ (56--84) \\
No-Go F1 & 0.14 & 0.33 & 0.67 \\
Macro-F1 & 0.20 & 0.45 & 0.77 \\
Deferral rate (Conditional-Go) & 65\% & 46\% & 11\% \\
Incorrect Go: reasoning / out-of-context & 19 / 2 & 15 / 3 & 1 / 5 \\
\bottomrule
\end{tabular}
\caption{Decision quality by design stage, approximately 200 decisions each. The full framework is policy rules + calibrated scorecard + historical context. Parentheses give 95\% Wilson intervals for the final stage. Decision counts are in Appendix~\ref{app:counts}.}
\label{tab:metrics}
\end{table}

\paragraph{Decision safety.} With calibrated context, 131 of 137 Go recommendations matched the reviewer's decision. Only one incorrect Go occurred where the agent had the evidence to reject the release. The other five were out-of-context errors: the historical data looked healthy, but the reviewers knew of business or feature changes that the data did not yet reflect. Of the 31 reviewer-rejected releases whose evidence was observable, the agent flagged 30 as No-Go or Conditional-Go (Appendix~\ref{app:counts}).

\paragraph{Decisiveness.} Naive prompting deferred 65\% of decisions because it lacked model-specific historical behavior to judge against; policy rules reduced this only to 46\%. With calibrated history, deferrals fell to 11\% while Go recall rose from 17\% to 80\%. Releases that were once routed to review by default are now resolved with evidence.

\paragraph{No-Go recommendations.} Decision-level No-Go precision in the final stage is 62\% (26 of 42): reviewers overrode 16 No-Go recommendations, of which 14 involved documented risk acceptance and 2 were judged not to reflect a real issue. Counting as errors only those two cases, 40 of 42 No-Go recommendations (95\%) were valid. This gap is the practical value of a No-Go in governance: it surfaces actionable risk, and the business decides whether to remediate or accept it.

\paragraph{Contribution of contextual calibration.} The largest step change came with the addition of calibrated historical context, which supplies model-specific historical behavior; the LLM itself was not replaced with a larger one. Because each stage also changed prompting and rules, this comparison is not an isolated ablation, and we read it as consistent with, rather than proof of, context being the main driver.

\paragraph{Productivity.} Table~\ref{tab:productivity} reports two different quantities. Per-model review effort is taken from the review team's sprint and ticket records of time spent on review tasks before and after deployment. Portfolio review time is the turnaround the team committed to stakeholders for a full release cycle, before and after deployment. Both come from operational records rather than a controlled timing study. Gains arise through two mechanisms. First, reviewers receive about ten findings and a risk score instead of about a thousand signals, so they validate conclusions rather than search for them. Second, portfolio-level synthesis enables triage: low-risk releases are confirmed quickly, and experts focus on models with elevated risk or conflicting evidence. Even when a release needs manual investigation, it arrives prioritized, summarized, and accompanied by diagnostic hypotheses.

\begin{table}[t]
\centering
\small
\begin{tabular}{p{5cm}p{3.5cm}p{5cm}}
\toprule
\textbf{Measure} & \textbf{Manual review} & \textbf{With agent} \\
\midrule
Reviewer input per model & About 1,000 signals & About 10 findings and a risk score \\
Human review effort per model & 1--2 days & About 2 hours \\
Portfolio review ($\approx$40 models) & Weeks & Days \\
\bottomrule
\end{tabular}
\caption{Productivity impact, with the same review team. Per-model effort is logged effort; portfolio review is committed turnaround.}
\label{tab:productivity}
\end{table}

\section{Human Oversight and Bias Safeguards}
\label{sec:safeguards}

The agent supports decisions; it does not make them. Human reviewers retain final release authority for every model, and the design addresses three known risks (Table~\ref{tab:bias}).

\paragraph{Automation bias.} Once reviewers validate conclusions rather than search for them, there is a risk of rubber-stamping \citep{parasuraman2010complacency,goddard2012automation}. Every recommendation carries the evidence behind it, so reviewers can directly inspect the supporting evidence and investigate deviations independently. Overrides are logged with reasons in episodic memory, which lets the team monitor reliance over time. In the final stage, reviewers overrode 22 of the 179 non-deferred recommendations (12\%): 16 No-Go recommendations shipped, 14 of them as documented risk acceptances, and 6 Go recommendations were rejected, 5 of them using context the agent did not have. Overrides in both directions are consistent with reviewers exercising independent judgment, although override rates alone do not establish that automation bias is absent; measuring erroneous acceptance of incorrect recommendations directly \citep{bucinca2021trust} is future work.

\paragraph{Masking of local exceptions.} Summaries and portfolio averages can hide a severe deviation in one model or segment, a risk related to aggregation bias \citep{suresh2021framework}. The hierarchy preserves granular exceptions through every tier: floor violations are flagged independently of the aggregate risk score, Tier~1 findings cite segment-level signals, and Tier~2 reports how many models each pattern affects, so a localized risk is not obscured by an otherwise healthy aggregate.

\paragraph{Limits of history.} Historical ranges cannot anticipate conditions that have not yet occurred. The five out-of-context errors are exactly this case, and they are why human contextual assessment remains part of every release.

\begin{table}[t]
\centering
\small
\begin{tabular}{p{3cm}p{5cm}p{6.2cm}}
\toprule
\textbf{Risk} & \textbf{How it arises} & \textbf{Mitigation} \\
\midrule
Automation bias & Reviewers over-rely on generated recommendations & Evidence attached to every finding; human authority over every release; overrides logged and monitored \\
Masking of local exceptions & Portfolio or model summaries conceal individual deviations & Signal-level floor violations kept separate; segment-level findings; affected-model counts and cross-model drift in Tier~2 \\
Historical limits & Ranges miss emerging business or market conditions & Human contextual review; out-of-context errors tracked and reported \\
\bottomrule
\end{tabular}
\caption{Bias and oversight safeguards.}
\label{tab:bias}
\end{table}

\section{Generalization}

Because every tier consumes governance signals rather than model internals, the architecture is agnostic to the model family: the same scorecard, tiers, and decision design apply to deep learning models, with feature-contribution signals (for example, shifts in SHAP attributions \citep{lundberg2017shap}) as a natural addition. This generality holds by design; empirical validation is limited to the evaluated ensemble and additive models. More broadly, the pattern applies to enterprise model portfolios beyond our setting: compute governance signals deterministically; calibrate each signal against the model's own history and past reviewer decisions; prioritize evidence so the LLM sees a few hundred relevant signals rather than a thousand; aggregate deviations into a risk score; and use an LLM to interpret, diagnose, summarize, and recommend, with a deferral option and human authority over the final decision. Each recommendation category carries value even when overridden: Go increases release confidence and reduces validation effort, Conditional-Go directs attention to specific uncertainties, No-Go identifies actionable risks and supports informed risk acceptance, and portfolio review surfaces systemic issues and cross-model dependencies.

\section{Limitations}

The evaluation comes from a single organization, covers ensemble and additive models, and uses approximately 200 decisions per stage; in particular, only about 36 No-Go decisions per stage are available, so No-Go metrics have wide intervals, and because the same models recur across decisions, the reported intervals are optimistic. The three stages change context and prompting together, and we do not report a baseline that thresholds the Tier~0 risk score alone, so the separate contributions of calibration, filtering, and LLM reasoning are not isolated. Agreement with reviewers is the reference label; it measures alignment with expert judgment rather than the realized outcome of each release. Tier~1 and Tier~2 findings and the diagnostic hypotheses are not rated individually; No-Go recommendation validity assesses whether the flagged issue was real, not whether the suggested causes were correct. New models initially lack historical context and require greater human involvement, and models with consistently weak history can look normal relative to themselves, which is why absolute floors remain in place. Diagnostic hypotheses are associative and require independent confirmation. Because reviewers saw the agent's recommendation before deciding, agreement may be inflated by anchoring. The contribution of portfolio synthesis is not isolated; the most informative next experiment is to replay the same releases with and without Tier~2, holding the model, scorecards, policy, memory cutoff, and generation settings fixed, and to track both errors it rescues and errors it introduces. Finally, the agent cannot see changes that have not reached the data; feeding known upcoming changes into the context is future work.

\section{Conclusion}

We present hierarchical LLM-based governance that combines deterministic statistical evidence, model-specific historical context, and cross-model reasoning to support risk-aware ML release decisions at enterprise scale. As ML platforms scale, the governance challenge is no longer generating metrics, but interpreting them consistently and efficiently; the framework transforms thousands of model-health signals into findings, portfolio-level insights, diagnostic hypotheses, and release recommendations, while leaving final authority with human reviewers.

In production, committed portfolio review turnaround decreased from weeks to days with the same review team; the framework raised Go recall from 17\% to 80\% at 96\% Go precision, and produced only one incorrect approval where the evidence was available. More broadly, our results suggest that structured context engineering and historical calibration are promising mechanisms for improving LLM-based governance decisions without requiring changes to the underlying language model. As model portfolios continue to grow faster than the teams that review them, this approach offers a path to governance that scales with the portfolio rather than with headcount.

\section*{Reproducibility and Data Availability}

The empirical evaluation was conducted within a proprietary enterprise environment. Due to confidentiality restrictions, production datasets, internal governance policies, and implementation-specific source code cannot be publicly released. To support independent implementation, we provide the statistical formulation of the scorecard (Section~3.1), the complete workflow (Algorithm~\ref{alg:framework}), the evaluation protocol and decision counts (Section~5 and Appendix~\ref{app:counts}), and a synthetic end-to-end example with illustrative inputs and outputs (Appendix~\ref{app:example}).

\bibliographystyle{plainnat}
\bibliography{refs}

\clearpage
\appendix
\section{Decision Counts and Additional Metrics}
\label{app:counts}

Table~\ref{tab:confusion} gives the decision counts behind every metric in the paper, and Table~\ref{tab:extra} reports additional metrics derived from them.

\begin{table}[h]
\centering
\small
\begin{tabular}{lccc}
\toprule
\textbf{Agent $\rightarrow$ reviewer final decision} & \textbf{Naive} & \textbf{Policy rules} & \textbf{Full framework} \\
\midrule
Go $\rightarrow$ Go & 28 & 72 & 131 \\
Go $\rightarrow$ No-Go, reasoning error & 19 & 15 & 1 \\
Go $\rightarrow$ No-Go, out-of-context & 2 & 3 & 5 \\
Conditional-Go $\rightarrow$ Go & 118 & 82 & 17 \\
Conditional-Go $\rightarrow$ No-Go & 11 & 9 & 4 \\
No-Go $\rightarrow$ Go, valid finding, risk accepted & 7 & 7 & 14 \\
No-Go $\rightarrow$ Go, finding judged incorrect & 11 & 3 & 2 \\
No-Go $\rightarrow$ No-Go & 4 & 9 & 26 \\
\midrule
Reviewer Go / No-Go & 164 / 36 & 164 / 36 & 164 / 36 \\
Agent Go / Conditional-Go / No-Go & 49 / 129 / 22 & 90 / 91 / 19 & 137 / 21 / 42 \\
\bottomrule
\end{tabular}
\caption{Decision counts per design stage (approximately 200 decisions each). All metrics in Table~\ref{tab:metrics} and Table~\ref{tab:extra} are computed from these counts.}
\label{tab:confusion}
\end{table}

\begin{table}[h]
\centering
\small
\begin{tabular}{lccc}
\toprule
\textbf{Metric} & \textbf{Naive} & \textbf{Policy rules} & \textbf{Full framework} \\
\midrule
Agreement on non-deferred decisions & 45\% & 74\% & 88\% \ (82--92) \\
Reviewer-rejected releases flagged (No-Go or Conditional-Go) & 42\% & 50\% & 83\% \ (68--92) \\
\quad excluding out-of-context cases & 44\% & 55\% & 97\% \ (84--99) \\
Reviewer overrides of non-deferred recommendations & 39 / 71 & 28 / 109 & 22 / 179 \\
\bottomrule
\end{tabular}
\caption{Additional metrics derived from Table~\ref{tab:confusion}.}
\label{tab:extra}
\end{table}

\section{Synthetic End-to-End Example}
\label{app:example}

This appendix traces a synthetic portfolio through Algorithm~\ref{alg:framework}. All model names, signals, and values are invented for illustration and do not come from the production system. The portfolio has four models. Models M1--M3 share an input feature, \emph{order-size mix}, whose upstream distribution has shifted; model M4 has one severe exception confined to one region.

\paragraph{Tier 0 input to Tier 1 (abridged, model M1).}
\begin{Verbatim}[fontsize=\small,frame=single]
{"model": "M1", "release": "R-24", "risk_score": 0.21,
 "floor_violations": [],
 "signals": [
  {"name": "psi_order_size_mix", "segment": "all",
   "current": 0.24, "range_p5_p95": [0.02, 0.10],
   "deviation": 1.75, "severity": "high", "importance": "high"},
  {"name": "top_kpi", "segment": "region_A",
   "current": 0.79, "range_p5_p95": [0.80, 0.88],
   "deviation": 0.13, "severity": "high", "importance": "critical"},
  {"name": "r2", "segment": "all", "current": 0.71,
   "range_p5_p95": [0.66, 0.78], "deviation": 0.0, "core": true}],
 "history": [{"release": "R-23", "recommendation": "Go",
   "reviewer": "Go", "findings": ["all signals in range"]}]}
\end{Verbatim}

\begin{table}[h]
\centering
\small
\begin{tabular}{lp{5.2cm}cp{5.2cm}}
\toprule
\textbf{Model} & \textbf{Tier 0 highlights} & \textbf{$R_m$} & \textbf{Tier 1 key finding} \\
\midrule
M1 & PSI order-size mix 0.24 (range 0.02--0.10); top KPI, region A, 0.79 (range 0.80--0.88) & 0.21 & KPI just below range, coinciding with input shift \\
M2 & PSI order-size mix 0.21 (range 0.03--0.11); KPI in range & 0.12 & Input shift without performance impact yet \\
M3 & PSI order-size mix 0.19 (range 0.02--0.12); KPI in range & 0.08 & Moderate input shift; performance healthy \\
M4 & Top KPI, region D, 0.52 below floor 0.60; all else in range & 0.05 & Severe, isolated degradation in a critical region \\
\bottomrule
\end{tabular}
\caption{Synthetic Tier~0 and Tier~1 outputs. M4 has the lowest aggregate risk score, yet the only floor violation.}
\label{tab:synthetic}
\end{table}

\paragraph{Tier 2 synthesis.} (1) The same shift in order-size mix appears in three of four models with the same onset release, which points to an upstream data change rather than three independent model problems. (2) The region-D degradation in M4 has no counterpart in other models and is reported as an isolated exception.

\paragraph{Tier 3 recommendations.}
\begin{itemize}
\item \textbf{M1: Conditional-Go.} Diagnostic hypothesis: the region-A KPI dip coincides with drift in order-size mix above threshold, which Tier~2 identifies as shared across three models and likely upstream. The deviation alone is small; release after the upstream change is verified.
\item \textbf{M2: Conditional-Go.} No performance impact yet, but the same shared cause applies; verify the upstream change before release.
\item \textbf{M3: Go.} Performance is healthy and the shift is smaller; the shared shift is noted for monitoring in the next cycle.
\item \textbf{M4: No-Go.} The floor violation in a critical region blocks release even though the aggregate risk score is the lowest in the portfolio and the rest of the portfolio is healthy.
\end{itemize}

\noindent The example shows the two behaviors described in Section~3: portfolio evidence changes the reading of an individual model (M1, M2), and a local exception survives summarization (M4). Every recommendation is still decided by a human reviewer.

\end{document}